\documentclass[10pt,twocolumn,letterpaper]{article}
\usepackage{cvpr}
\usepackage{microtype}

\definecolor{cvprblue}{rgb}{0.21,0.49,0.74}
\usepackage[pagebackref,breaklinks,colorlinks,allcolors=cvprblue]{hyperref}

\def\confName{CVPR}
\def\confYear{2027}

\title{Expert-Inversion Priors: Where Frozen Flow-Matching Policies Should Begin}

\author{
Haorun Jia$^{1,2}$\thanks{Equal contribution; work done during internships at HUST.}
\quad
Yiming Feng$^{1,2,*}$
\quad
Yuhang Su$^{1}$\thanks{Project lead.}
\\[3pt]
Yu Liu$^{3}$
\quad
Jianjun Li$^{1}$
\quad
Zhiyuan Ma$^{1}$\thanks{Corresponding author.}
\\[5pt]
$^{1}$Huazhong University of Science and Technology\\
$^{2}$China University of Geosciences (Wuhan)\\
$^{3}$Institute of Information Engineering, Chinese Academy of Sciences
}

\makeatletter
\providecommand\IfFormatAtLeastTF[3]{#3}
\IfFormatAtLeastTF{2025-06-01}{%
  \RemoveFromHook{build/column/before}[lineno]
  \AddToHook{cmd/@outputdblcol/before}{%
    \setbox\@outputbox\vbox{%
      \protected@write\@auxout{}{%
        \string\def\string\@LN@column{\if@firstcolumn1\else2\fi}}%
      \box\@outputbox}}%
}{}
\makeatother

\begin{document}

\maketitle

\begin{abstract}

Flow-matching robot policies have demonstrated strong performance, yet typically sample from random
Gaussian noise without explicitly guiding starting-point sampling using expert demonstrations. We
investigate action inversion as an interface for such guidance. Our theoretical analysis shows that
matching expert conditional starting-point distributions reduces expert--policy action-distribution
mismatch, while experiments reveal the behavioral value of expert starting points and their
correspondence with the current observation. Motivated by these findings, we introduce
Expert-Inversion Prior (EIP), which learns observation-conditioned priors from expert-inverted
starting points, incorporating expert information while retaining distributional action generation.
We instantiate EIP with conditional Gaussian and conditional Flow priors. Across 12 simulation
tasks, EIP-Gaussian and EIP-Flow improve average success over the base policies by 25.5 and 25.8
percentage points on FM-UNet, and by 20.5 and 21.8 percentage points on FM-DiT, respectively. Across
four real-world tasks, the corresponding gains are 27.5 and 25.0 percentage points. These
improvements require neither action-generator updates nor additional demonstrations. Reduced-step
inference further improves success over the standard baselines while reducing latency by 20\%-58\%
in our evaluations. These findings provide theoretical and empirical insights into expert-guided
starting-point sampling for robot policies.

\end{abstract}

\section{Introduction}\label{sec:intro}

Flow-matching robot policies formulate action generation as a conditional transport process that
transforms a \emph{Gaussian} noise sample into an action chunk conditioned on the current
observation~\cite{black2024pi0,lipman2023flow,nvidia2025groot,intelligence2025pi05,shukor2025smolvla}.
By modeling conditional action distributions, these policies can represent multiple modes of
behavior under the same observation and have demonstrated strong performance across manipulation
tasks. Variation in generated actions under a fixed observation arises from the sampled starting
points. However, these starting points are typically drawn from a fixed standard \emph{Gaussian}
distribution: expert demonstrations supervise the action generator, but do not explicitly shape a
starting-point prior. When a gap remains between policy-generated and expert behavior, a natural
question arises: can existing expert demonstrations guide starting-point sampling while retaining
the capacity to represent multimodal behaviors, improving inference without updating the action
generator or collecting additional demonstrations?

\begin{figure*}[t]
  \centering
  \includegraphics[width=\textwidth]{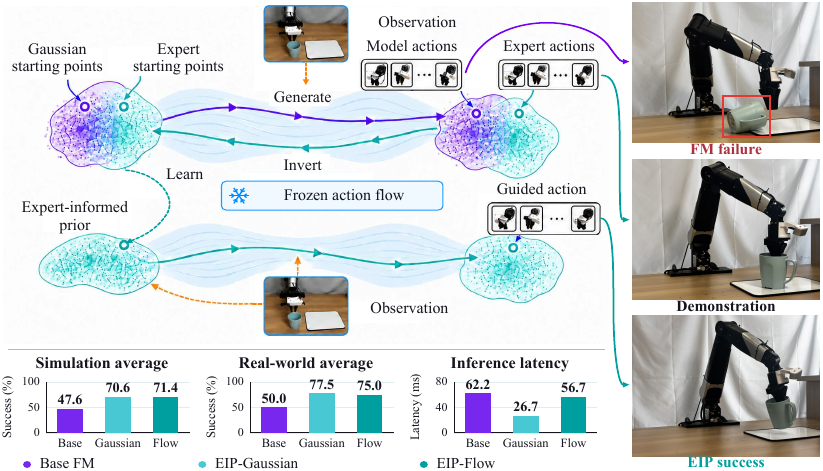}
  \caption{Overview of Expert-Inversion Prior (EIP). Expert actions are inverted through a frozen action
generator to supervise observation-conditioned starting-point sampling. At inference, the learned
prior guides the same generator without additional demonstrations or generator updates. Paired
rollout examples illustrate different execution outcomes, while the plots summarize average
simulation and real-world success rates and inference latency.}
  \label{fig:overview}
\end{figure*}

Recent work has explored starting-point selection and noise-space guidance for robot policies
through reward optimization, historical information reuse, and execution
constraints~\cite{chen2026inspo,jia2026a2a,kang2026warmprior,simsir2026lpds,wagenmaker2025dsrl,zhang2026dlsrl},
establishing starting points as an important interface for influencing policy behavior. Meanwhile,
image inversion recovers sampling starting points from reference images to support reconstruction
and editing~\cite{mokady2023null,song2021denoising}, and recent action-inversion methods extend this
perspective to reference-guided control, temporal plan reuse, and adaptation from expert
corrections~\cite{cao2026segdiff,ho2026paint,lu2026unisteer,murray2026flowdagger,tang2026frs}. These
advances show that reference behaviors can be mapped into starting-point information that guides
subsequent generation, providing an interface for guiding starting-point sampling using expert
demonstrations. Unlike prior work, we take a deep dive into the distributions produced by expert
action inversion, their relationships with observations and generated actions, and how they can
guide starting-point sampling.

We organize our study around three connected questions: \emph{What distribution does expert action
inversion produce?} \emph{How does this distribution relate to observations and generated actions?}
\emph{How should this information be used?} First, through comparisons among Gaussian starting
points, starting points obtained by inverting model-generated actions, and those inverted expert
actions, we observe differences between the distribution of expert-inverted starting points and the
Gaussian prior. Analysis of conditional invertible transport explains this observation: The KL
divergence between the expert-inverted starting-point distribution and the Gaussian prior equals
that between the expert action distribution and the policy-generated action distribution. Second, we
use a conditional KL decomposition to distinguish information in the marginal starting-point
distribution from the correspondence between observations and starting points, and compare Gaussian
sampling, random expert starting-point sampling, and observation-based retrieval in closed-loop
execution. The results show that marginal expert starting points provide useful guidance in some
configurations, while observation-based starting-point selection yields more consistent
improvements. Finally, as illustrated in Figure~\ref{fig:overview}, we introduce Expert-Inversion
Prior (EIP) to guide starting-point sampling with expert information while retaining the capacity to
represent multimodal action distributions. EIP learns conditional starting-point priors from
inverted expert demonstrations and decodes sampled starting points through the frozen action
generator. We consider two implementations, EIP-Gaussian and EIP-Flow, and conduct extensive
experiments demonstrating their effectiveness in improving task success and reducing inference
latency, without updating the action generator or collecting additional demonstration data.

Our main contributions are:

\begin{itemize}
  \item We show that, under inversion, the KL divergence between the expert-inverted starting-point
distribution and the Gaussian distribution equals that between the expert and policy action
distributions. This provides a theoretical basis for improving starting-point sampling through
expert-inversion supervision.
  \item We distinguish the marginal expert starting-point distribution from observation--starting-point
correspondence, showing how both guide action generation and how observation-based selection can
provide additional benefits.
  \item We introduce EIP-Gaussian and EIP-Flow for observation-conditioned starting-point sampling with a
frozen action generator and no additional demonstrations. They improve average success over the
baselines by 20.5-25.8 percentage points across 12 simulation tasks and by 27.5 and 25.0 percentage
points, respectively, across four real-world tasks. Reduced-step inference reduces latency by
20-58\% relative to the baselines in three of four evaluated configurations.
\end{itemize}

\section{Related Work}\label{sec:related}

\subsection{Image Inversion and Controllable Generation}\label{sec:image-inversion}

Image inversion maps reference images into the latent representations of pretrained generative
models to support reconstruction and subsequent editing. Early work such as Image2StyleGAN
investigates embedding real images into GAN latent spaces~\cite{abdal2019image2stylegan}, while
subsequent studies examine reconstruction fidelity and editability as related but distinct
objectives. In diffusion models, DDIM provides deterministic sampling trajectories that support
approximate inversion~\cite{song2021denoising}, while Null-text Inversion and EDICT improve
reconstruction and editing through conditioning optimization and invertible process construction,
respectively~\cite{mokady2023null,wallace2023edict}. Prompt-to-Prompt further demonstrates how
internal representations can control image structure and semantic changes~\cite{hertz2023prompt}.
These studies motivate using reference data to guide frozen generators while distinguishing
reconstruction fidelity from downstream usefulness. We investigate this distinction in robot action
generation by examining expert-inverted starting-point distributions and their value under the
current observation.

\subsection{Robot Action Inversion}\label{sec:action-inversion}

Recent studies use action inversion to connect reference behaviors with generative robot policies.
SegDiff employs DDIM inversion to reuse and refine historical action plans~\cite{cao2026segdiff}.
Flow Reversal Steering (FRS) uses reverse flow integration to guide generation from reference
actions; its DSBC method also learns a noise policy from inversion-derived targets, including
offline demonstrations~\cite{tang2026frs}. PAINT selects initial noise through backward inversion to
improve consistency between asynchronously executed action chunks~\cite{ho2026paint}. FlowDAgger and
UniSteer use expert corrections for noise-space supervision and policy
adaptation~\cite{lu2026unisteer,murray2026flowdagger}. Our study examines the distribution produced
by inverting expert demonstrations, separates numerical inversion error from expert--policy
distribution mismatch, and evaluates the role of observation--starting-point correspondence. We then
model an observation-conditioned distribution of expert-inverted starting points for sampling
through a frozen action generator.

\subsection{Starting-Point Modeling and Guidance for Robot Policies}\label{sec:guidance}

Generative robot policies commonly sample actions from a simple source distribution; Diffusion
Policy established conditional action generation as an effective approach to visuomotor
control~\cite{chi2023diffusion}. Subsequent work has explored how the choice of starting points
affects behavior. DSRL learns a reinforcement learning policy in the noise space of a frozen
generator~\cite{wagenmaker2025dsrl}, while LP-DS uses constrained noise
perturbations~\cite{simsir2026lpds}. A2A, FLASH, MARS, and WarmPrior incorporate information from
execution or action history into
initialization~\cite{bai2026flash,jia2026mars,jia2026a2a,kang2026warmprior}. Streaming Flow Policy
samples near the previous action to support incremental action generation~\cite{jiang2025streaming}.
Closely related to our setting, LAFM uses a latent action model to select an observation-dependent
source distribution from a learned library~\cite{machado2026lafm}. EIP instead derives supervision
for the starting-point distribution by inverting existing expert actions through a frozen generator.
We study the resulting marginal and observation-conditioned distributions and instantiate
conditional sampling with EIP-Gaussian and EIP-Flow.

\section{What Are Inverted Starting Points?}\label{sec:starting-points}

Standard flow-matching policies generate actions from starting points sampled from a \emph{Gaussian}
distribution. To use expert demonstrations to guide this sampling process, we need to understand
whether inverting expert actions yields a different starting-point distribution and what such
differences represent. Section~\ref{sec:flow} introduces flow matching and action inversion.
Section~\ref{sec:diagnostics} compares expert-inverted starting points with Gaussian starting points
and inversions of model-generated actions, using numerical controls to assess the contribution of
inversion error. Section~\ref{sec:interpretation} explains the relationship between starting-point
and action distributions, providing a theoretical basis for learning expert-informed starting-point
priors.

\begin{figure*}[t]
  \centering
  \includegraphics[width=\textwidth]{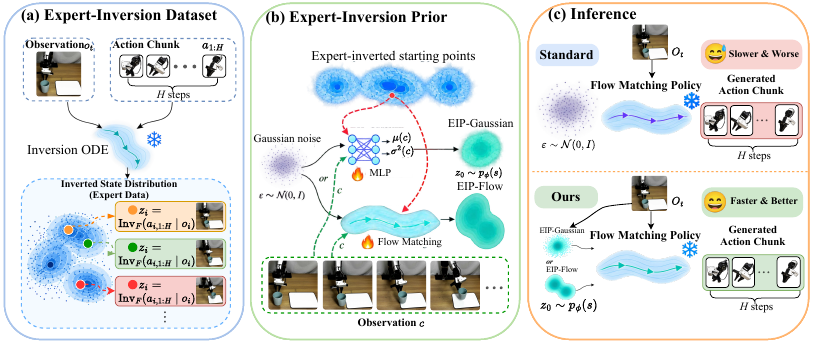}    
  \caption{Overview of Expert-Inversion Prior (EIP). (a) Expert action chunks are inverted under their
associated observations using the frozen action generator to construct starting-point supervision.
(b) The illustrated EIP-Flow learns a conditional transport from Gaussian noise to expert-inverted
starting points; EIP-Gaussian instead predicts a conditional diagonal Gaussian. (c) At inference,
either learned prior samples an observation-conditioned starting point, which is decoded by the same
frozen action generator. Prior learning uses existing demonstrations without updating the action
generator or collecting additional data.}
  \label{fig:method}
\end{figure*}

\subsection{Flow Matching and Action Inversion}\label{sec:flow}

Let $c$ denote the observation condition and $A\in\mathbb{R}^D$ a complete normalized action chunk.
Flow matching learns a time-dependent velocity field $v_\theta(x_t,t,c)$ that transports noise into
actions~\cite{lipman2023flow}. Starting from $z\sim\gamma=\mathcal{N}(0,I_D)$, generation integrates
the following ODE, defining the conditional map $A=F_c(z)$:
\begin{equation}
  \frac{\mathrm{d}x_t}{\mathrm{d}t}=v_\theta(x_t,t,c),\qquad x_0=z,\quad A=x_1.
  \label{eq:generation}
\end{equation}
Action inversion uses the same velocity field with fixed model parameters and observation condition
to integrate backward from an expert action chunk $A^E$ at $t=1$ to
$t=0$~\cite{chen2018neural,grathwohl2019ffjord,hairer1993solving}. For an invertible flow solved
exactly, this recovers $z^E=F_c^{-1}(A^E)$. Equivalently, setting $s=1-t$ gives:
\begin{equation}
  \frac{\mathrm{d}y_s}{\mathrm{d}s}=-v_\theta(y_s,1-s,c),\qquad y_0=A^E,\quad z^E=y_1.
  \label{eq:inversion}
\end{equation}
\subsection{Numerically Controlled Distribution Diagnostics}\label{sec:diagnostics}

We compare three sets of starting points across frozen FM-UNet, FM-DiT, and $\pi_0$ policies:
\emph{Gaussian} samples, inverted model-generated actions, and inverted expert actions. FM-UNet and
FM-DiT are evaluated on the same two tasks using 128 test-split action chunks per task. For $\pi_0$,
we evaluate 50 samples per task and compute statistics over the seven active action channels across
the 50-step prediction horizon, excluding padded channels. We report the sliced Wasserstein distance
($\mathrm{SW}_2$) to an independent standard Gaussian sample set to quantify distributional
differences, and the mean squared norm, $N^{-1}\sum_{i=1}^{N}\lVert z_i\rVert_2^2$, to characterize
starting-point scale. Within each configuration, all three sets use matched sample counts, the same
Gaussian reference, and the same projection directions. The Gaussian-to-Gaussian distance provides a
finite-sample baseline rather than an expected zero value. Metric definitions are provided in Supp.
Sec. B.3. Numerical recovery protocols and solver-convergence studies are detailed in Supp. Secs.
B.2, B.5, and B.6.

\begin{figure*}[t]
  \centering
  \includegraphics[width=\textwidth]{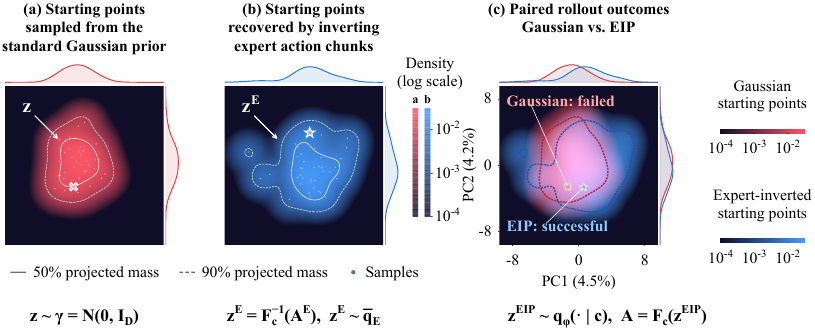}
  \caption{Starting-point distributions and paired rollout outcomes on RoboMimic Square with a frozen FM-UNet.
(a,b) Gaussian and expert-inverted starting-point densities in a shared PCA projection; solid and
dashed contours enclose 50\% and 90\% of projected mass. Markers identify a Gaussian sample and the
corresponding expert-inverted point. (c) Overlaid densities with a Gaussian-failure/EIP-success
example under the same initial observation; the successful EIP sample is distinct from the
expert-inverted point in (b). Top and right curves show marginal densities. Colors indicate density
on a logarithmic scale.}
  \label{fig:starting-points}
\end{figure*}

Expert-inverted starting points exhibit larger sliced Wasserstein distances to the Gaussian
reference than the Gaussian and model-inversion controls across the evaluated configurations. A
separate CloseBox convergence study shows that this mismatch persists as numerical error decreases:
at FP32 RK4-256, starting-point recovery and expert-action reconstruction RMSEs reach $1.006\times
10^{-6}$ and $3.941\times 10^{-8}$, while the expert-to-Gaussian distance remains approximately
0.4033, compared with 0.2078 for the Gaussian control (Supp. Sec. B.5).
Figure~\ref{fig:starting-points} visualizes the projected distributions on Square and a paired
Gaussian-failure/EIP-success example under the same initial observation.

\subsection{Distributional Interpretation}\label{sec:interpretation}

To explain the observed deviations of expert-inverted starting-point distributions from the Gaussian
prior, we analyze how inversion transforms the discrepancy between expert and policy-generated
action distributions. Fix an observation condition $c$. Assume $F_c$ is a diffeomorphism and the
relevant distributions admit densities with finite KL divergences. Then, the following KL identity
holds:
\begin{equation}
  D_{\mathrm{KL}}\!\left(q_E(\cdot\mid c)\,\|\,\gamma\right) = D_{\mathrm{KL}}\!\left(p_E(\cdot\mid c)\,\|\,p_\theta(\cdot\mid c)\right).
  \label{eq:gaussian-kl}
\end{equation}
The derivation is provided in Supp. Sec. A.1. This relation explains why expert-inverted
starting-point distributions can differ from the standard Gaussian prior even when inversion is
accurate: inversion preserves the underlying expert--policy distribution mismatch, expressing it in
starting-point space. The Gaussian prior is recovered exactly only when the base policy perfectly
matches the expert conditional action distribution under the same observation condition.

This analysis also suggests how the discrepancy can be corrected. Let $q_\phi(\cdot\mid c)$ be a
learned starting-point distribution and $p_\phi(\cdot\mid c)=(F_c)_{\#}q_\phi(\cdot\mid c)$ the
action distribution induced by the frozen generator. Under the same assumptions,
\begin{equation}
  D_{\mathrm{KL}}\!\left(q_E(\cdot\mid c)\,\|\,q_\phi(\cdot\mid c)\right) = D_{\mathrm{KL}}\!\left(p_E(\cdot\mid c)\,\|\,p_\phi(\cdot\mid c)\right).
  \label{eq:learned-kl}
\end{equation}
Therefore, reducing the discrepancy between the learned and expert starting-point distributions
equivalently reduces the discrepancy between their generated action distributions. Exact
starting-point matching recovers the expert conditional action distribution without modifying the
action generator. This identifies expert inversion as a target for conditional starting-point
learning. The next section examines the relationships among starting points, observations, and
generated actions.

\section{How Do Starting Points and Observations Jointly Shape Action Generation?}\label{sec:observations}

Expert inversion expresses expert--policy distribution mismatch in starting-point space, but
generation depends jointly on the starting point and the observation. We therefore distinguish
information in the marginal expert starting-point distribution from its correspondence with
observations.

Let $\rho(c)$ denote the observation distribution, and define
\begin{equation}
  q_E(c,z)=\rho(c)q_E(z\mid c),\qquad \bar q_E(z)=\int \rho(c)q_E(z\mid c)\,\mathrm{d}c.
  \label{eq:joint}
\end{equation}
For an observation-independent starting-point distribution $r(z)$, let $p_r(\cdot\mid
c)=(F_c)_{\#}r$. Under the invertibility, density, and finite-divergence assumptions of
Section~\ref{sec:starting-points},
\begin{equation}
  \begin{aligned}
    \mathbb{E}_{c\sim\rho}D_{\mathrm{KL}}(p_E(\cdot\mid c)\,\|\,p_r(\cdot\mid c))
      &= \mathbb{E}_{c\sim\rho}D_{\mathrm{KL}}(q_E(\cdot\mid c)\,\|\,r) \\
      &= D_{\mathrm{KL}}(\bar q_E\,\|\,r) + I_{q_E}(C;Z).
  \end{aligned}
  \label{eq:decomposition}
\end{equation}
The derivation appears in Supp. Sec. A.2. The first term measures marginal distribution mismatch,
while the second captures observation--starting-point dependence. Setting $r=\bar q_E$ eliminates
the first term but leaves a residual conditional action-distribution mismatch whenever
$I_{q_E}(C;Z)>0$.

We examine the behavioral implications using a training-only bank
$\mathcal{B}=\{(c_i,z_i^E)\}_{i=1}^M$, comparing Gaussian sampling, uniform random expert
starting-point sampling, and observation-based nearest-neighbor retrieval. Random sampling uses
marginal expert information; retrieval additionally exploits observation correspondence. All methods
select starting points at each step with the same frozen generator, normalization, decoder, and
evaluation initial states; see Supp. Sec. C.

Table~\ref{tab:retrieval} illustrates the value of expert starting-point information and observation
correspondence. For UNet, random expert sampling and retrieval perform similarly, with random
sampling improving OpenDrawer from 36.7\% to 82.0\%. For DiT, retrieval further improves success
over random expert sampling from 40.0\% to 86.0\% on OpenDrawer and from 90.0\% to 96.0\% on
BowlOnPlate. Together with the analysis, these results motivate learning observation-conditioned
starting-point distributions to exploit both sources of information.

\begin{table}[t]
\centering
\caption{Closed-loop success rates (\%) on LIBERO-Goal. Each method uses the same 50 initial states and three
sampling seeds. Expert starting points come exclusively from the training bank.}
\label{tab:retrieval}
\small
\setlength{\tabcolsep}{2pt}
\begin{tabular*}{\linewidth}{@{}c@{\extracolsep{\fill}}cccc@{}}
\toprule
Model & Task & Gaussian & Random expert & Retrieval \\
\midrule
UNet & OpenDrawer  & 36.7 & 82.0 & 80.0 \\
     & BowlOnPlate & 89.3 & 89.3 & 90.0 \\
\midrule
DiT  & OpenDrawer  & 46.7 & 40.0 & 86.0 \\
     & BowlOnPlate & 70.7 & 90.0 & 96.0 \\
\bottomrule
\end{tabular*}
\end{table}

\section{How Can Inverted Starting Points Improve Inference?}\label{sec:inference}

The preceding section shows that expert-inverted starting points can guide action generation and
that their correspondence with the current observation matters. Our goal is to use expert-inversion
supervision to shape the conditional starting-point sampling distribution. We therefore introduce
\emph{Expert-Inversion Prior} (EIP): we invert existing expert demonstrations, learn an
observation-conditioned prior, and sample from it to initialize the frozen action generator. We
consider two implementations, \emph{EIP-Gaussian} and \emph{EIP-Flow}, which differ in how they represent and
sample this conditional distribution. Figure~\ref{fig:method} illustrates the framework.

\subsection{Learning Expert-Inversion Priors}\label{sec:priors}

\begin{table}[t]
\centering
\caption{Success rates (\%) on the configurations of Table~\ref{tab:retrieval} (50 initial states, sampling
seed 0). Learned methods: mean $\pm$ std over three prior-training seeds. Base uses one sampling
seed and thus differs from Table~\ref{tab:retrieval}.}
\label{tab:learned}
\footnotesize
\setlength{\tabcolsep}{2pt}
\begin{tabular*}{\linewidth}{@{}l@{\extracolsep{\fill}}ccccc@{}}
\toprule
Config. & Base & 1-NN & MLP & EIP-Gaussian & EIP-Flow \\
\midrule
Drawer / UNet & 40.0 & 80.0 & $82.7\pm3.1$ & $84.0\pm2.0$ & $\mathbf{86.0}\pm3.5$ \\
Drawer / DiT  & 46.0 & 86.0 & $94.0\pm3.5$ & $95.3\pm1.2$ & $\mathbf{97.3}\pm1.2$ \\
Bowl / UNet   & 90.0 & 90.0 & $\mathbf{96.7}\pm2.3$ & $94.7\pm3.1$ & $96.0\pm0.0$ \\
Bowl / DiT    & 68.0 & 96.0 & $98.7\pm2.3$ & $\mathbf{99.3}\pm1.2$ & $97.3\pm3.1$ \\
\midrule
Average       & 61.0 & 88.0 & $93.0\pm0.5$ & $93.3\pm0.8$ & $\mathbf{94.2}\pm1.3$ \\
\bottomrule
\end{tabular*}
\end{table}

For each expert action chunk $A_i^E$ and its observation encoding $c_i$, inversion produces
$\widetilde z_i^E=\widetilde I_{c_i}(A_i^E)$. These pairs form the supervision dataset
$\mathcal{D}_{\mathrm{inv}}=\{(c_i,\widetilde z_i^E)\}_{i=1}^M$. The action generator, observation
encoder, and base-policy normalization remain fixed. To reduce inversion cost, we retain every
eighth eligible window and the final eligible window of each demonstration, while preserving every
coordinate of each complete action chunk. Details are provided in Supp. Sec. E.

Our goal is to guide starting-point sampling with observation-dependent expert information while
retaining the capacity to represent multimodal action distributions. For a frozen deterministic
action flow, predicting a single starting point yields a single action chunk under a fixed
observation. Instead, we learn a conditional starting-point distribution from expert-inverted
demonstrations, allowing expert supervision to shape both where starting points are sampled and how
they vary. We instantiate this principle with EIP-Gaussian for lightweight mean-and-variance
modeling and EIP-Flow for more flexible joint distribution modeling.

\paragraph{EIP-Gaussian.} A network predicts the conditional mean $\mu_\phi(c)$ and positive standard deviations
$\sigma_\phi(c)$. It is trained by minimizing Gaussian negative log-likelihood, up to an additive
constant:
\begin{equation}
  \begin{aligned}
    \mathcal L_{\mathrm G} = \mathbb E_{(c,\widetilde z_E)\sim\mathcal D_{\mathrm{inv}}}
    \frac{1}{D}\sum_{j=1}^{D}\Bigg[&
       \frac{(\widetilde z_{E,j}-\mu_{\phi,j}(c))^2}{2\sigma_{\phi,j}(c)^2} \\
       &+ \log\sigma_{\phi,j}(c)\Bigg].
  \end{aligned}
  \label{eq:gaussian-loss}
\end{equation}
At inference, it samples $z=\mu_\phi(c)+\sigma_\phi(c)\odot\epsilon$, where $\epsilon\sim\mathcal
N(0,I_D)$.

\begin{table}[t]
\centering
\caption{Macro-average success (\%) over the configurations of Table~\ref{tab:learned} under initial
end-effector pose shifts (prior seed 0; $4\times50$ rollouts per cell). Shifts 1--3 push with
magnitude 0.3/0.6/1.0 for 5 settle steps, shift 4 with 1.0 for 8 steps. $k$-NN averages the $k$
nearest starting points; ``--'': not evaluated.}
\label{tab:shifts}
\footnotesize
\setlength{\tabcolsep}{2pt}
\begin{tabular*}{\linewidth}{@{}l@{\extracolsep{\fill}}ccccccc@{}}
\toprule
Shift & Base & 1-NN & 5-NN & 20-NN & MLP & EIP-G & EIP-F \\
\midrule
None    & 61.0 & 88.0 & 93.5 & \textbf{95.5} & 93.5 & 92.5 & 94.0 \\
Shift 1 & 61.0 & 85.5 & -- & -- & 86.0 & \textbf{92.0} & 89.0 \\
Shift 2 & 57.5 & 71.0 & -- & -- & \textbf{79.0} & 77.5 & 75.0 \\
Shift 3 & 43.0 & 58.0 & 56.5 & 57.5 & \textbf{73.0} & 65.0 & -- \\
Shift 4 & 34.5 & 46.0 & 43.0 & 43.5 & 53.0 & \textbf{55.0} & -- \\
\bottomrule
\end{tabular*}
\end{table}

\paragraph{EIP-Flow.} A separate conditional velocity field $u_\phi$ transports Gaussian noise to expert-inverted starting
points. For $\epsilon\sim\mathcal N(0,I_D)$ and $\tau\sim\mathcal U[0,1]$, define
$z_\tau=(1-\tau)\epsilon+\tau\widetilde z_E$ and optimize
\begin{equation}
  \mathcal L_{\mathrm F}=\mathbb E_{(c,\widetilde z_E),\epsilon,\tau}\,\frac1D\,\lVert u_\phi(z_\tau,\tau,c)-(\widetilde z_E-\epsilon)\rVert_2^2.
  \label{eq:flow-loss}
\end{equation}
At inference, integrating $\mathrm{d}z_\tau/\mathrm{d}\tau=u_\phi(z_\tau,\tau,c)$ from
$z_0=\epsilon$ yields a starting point $z_1$. The learned prior Flow operates in starting-point
space, while the frozen action Flow decodes the resulting point as $A=F_c(z_1)$. Supp. Sec. D
details the architectures, optimization, and checkpoint-selection rules.

\paragraph{Deterministic MLP control.} As a deterministic control, we train an observation-conditioned MLP $f_\psi(c)$ on the same
inversion targets by minimizing
\begin{equation}
  \mathcal L_{\mathrm{MLP}}=\mathbb E_{(c,\widetilde z_E)\sim\mathcal D_{\mathrm{inv}}}\,\frac1D\lVert f_\psi(c)-\widetilde z_E\rVert_2^2.
  \label{eq:mlp-loss}
\end{equation}
At inference, it returns a single starting point for each observation. Unlike EIP-Gaussian and
EIP-Flow, it does not model or sample a conditional starting-point distribution; we therefore use it
as a deterministic comparison to assess the benefits of distributional starting-point modeling.

\subsection{Evaluation across Tasks and Policy Architectures}\label{sec:evaluation}

\begin{figure*}[t]
  \centering
  \includegraphics[width=\textwidth]{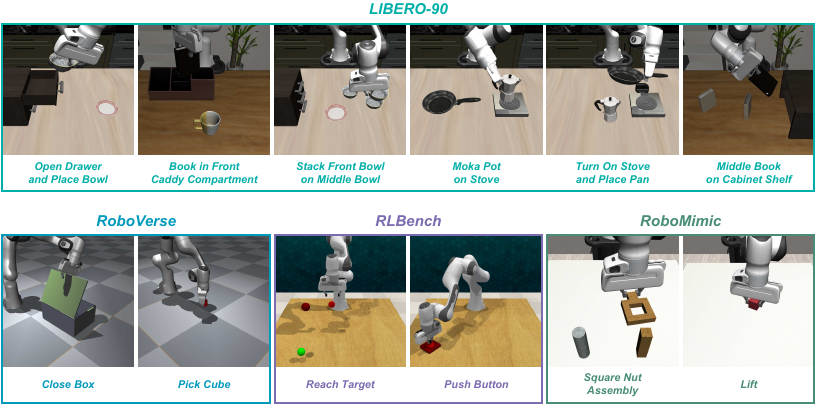}
  \caption{Representative task scenes from the simulation benchmarks used in our evaluation.}
  \label{fig:simulation}
\end{figure*}

\begin{table*}[t]
\centering
\caption{Success rates (\%) on 12 simulation tasks. Each cell reports UNet / DiT. The four row groups
correspond to LIBERO-90~\cite{liu2023libero}, RoboVerse~\cite{geng2025roboverse},
RLBench~\cite{james2020rlbench}, and RoboMimic~\cite{mandlekar2021matters}. All methods use 50
matched initial states and the same frozen action checkpoint per task and backbone; learned priors
use seed 0. Action generation uses 10 integration steps, and EIP-Flow uses 16 prior steps. Bold
marks the highest success rate among the displayed methods for each task and backbone, including
ties.}
\label{tab:simulation}
\small
\setlength{\tabcolsep}{2pt}
\begin{tabular*}{\linewidth}{@{}l@{\extracolsep{\fill}}cccc@{}}
\toprule
Task & Base FM & Conditional MLP & EIP-Gaussian & EIP-Flow \\
\midrule
Open Drawer \& Place Bowl & 56 / 42 & 96 / \textbf{100} & 96 / \textbf{100} & \textbf{98} / 98 \\
Book in Front Caddy & 4 / 52 & \textbf{40} / 58 & 36 / 60 & \textbf{40} / \textbf{66} \\
Stack Front Bowl & 46 / 24 & \textbf{94} / 72 & 86 / 68 & 92 / \textbf{82} \\
Moka Pot on Stove & 38 / 66 & 84 / 96 & \textbf{88} / \textbf{100} & 86 / 98 \\
Turn On Stove \& Place Pan & 62 / 54 & 92 / 82 & \textbf{94} / \textbf{98} & 90 / 92 \\
Middle Book on Cabinet Shelf & 22 / 94 & 50 / 92 & 52 / \textbf{96} & \textbf{76} / 94 \\
\midrule
Close Box & 54 / 88 & 70 / 94 & \textbf{78} / \textbf{96} & 70 / 92 \\
Pick Cube & 8 / 24 & 4 / 20 & \textbf{14} / 22 & 6 / \textbf{42} \\
\midrule
Reach Target & 14 / 18 & 28 / 24 & \textbf{30} / 18 & 28 / \textbf{30} \\
Push Button & 50 / 66 & 44 / 70 & \textbf{56} / \textbf{74} & 46 / 66 \\
\midrule
Square & 46 / 16 & 70 / \textbf{58} & \textbf{76} / \textbf{58} & \textbf{76} / 46 \\
Lift & 98 / \textbf{100} & 98 / \textbf{100} & 98 / \textbf{100} & \textbf{100} / \textbf{100} \\
\bottomrule
\end{tabular*}
\end{table*}

\begin{figure*}[t]
  \centering
  \includegraphics[width=\textwidth]{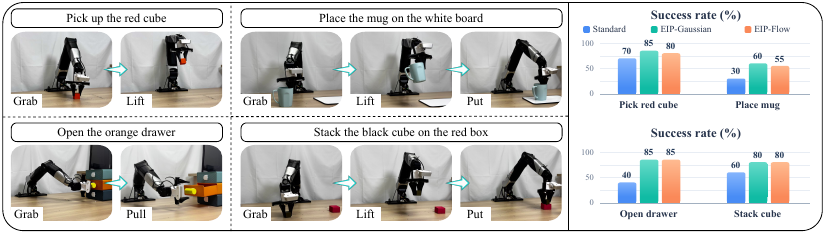}
  \caption{Real-world manipulation tasks and success rates. We compare standard Gaussian initialization,
EIP-Gaussian, and EIP-Flow on four tasks. Each method was evaluated over 20 rollouts per task under
the same task setup.}
  \label{fig:real-world}
\end{figure*}

\paragraph{Simulation Evaluation.} To evaluate starting-point guidance across manipulation tasks and benchmarks, we consider 12 tasks
from LIBERO-90~\cite{liu2023libero}, RoboVerse~\cite{geng2025roboverse},
RLBench~\cite{james2020rlbench}, and RoboMimic~\cite{mandlekar2021matters}. We evaluate EIP-Gaussian
and EIP-Flow with FM-UNet~\cite{lipman2023flow} and
FM-DiT~\cite{lipman2023flow,peebles2023scalable}, comparing them against the corresponding base
policies. All methods share the same frozen action checkpoint within each task--architecture
configuration and use no additional demonstration data. Table~\ref{tab:simulation} reports
fixed-step success rates, while Figure~\ref{fig:simulation} shows representative task scenes.
Experimental details are provided in Supp. Sec. F.

\paragraph{Real-World Evaluation.} We further evaluate EIP on a physical robot across four manipulation tasks: picking up a red cube,
placing a mug on a white board, opening an orange drawer, and stacking a black cube on a red box. We
compare standard Gaussian initialization with EIP-Gaussian and EIP-Flow using the same fixed action
generator. Each method is evaluated over 20 rollouts per task under the same task setup.
Figure~\ref{fig:real-world} presents the task procedures and success rates. Averaged across the four
tasks, EIP-Gaussian and EIP-Flow improve success over standard initialization by 27.5 and 25.0
percentage points, respectively. These results show that expert-informed starting points can improve
physical manipulation without updating the action generator.

Reduced-step inference has different costs for the two priors. EIP-Gaussian reduces measured latency
from 77.5 to 32.2 ms with FM-UNet and from 47.0 to 21.1 ms with FM-DiT, while improving success in
both cases. EIP-Flow requires additional integration steps to sample a starting point: its latency
decreases by 19.6\% with FM-UNet but increases by 8.9\% with FM-DiT relative to the corresponding
ten-step base policy.

\begin{table}[t]
\centering
\caption{Success rate and inference latency on LIBERO-90 Open Drawer \& Place Bowl, using 50 matched
evaluation initial states. Latency is averaged over 30 timed repetitions after warm-up on an RTX
5090, using cached observation conditions and including learned-prior sampling, action generation,
and output transfer to CPU. Observation encoding, preprocessing, and simulation are excluded. $a$
and $p$ denote action and prior integration steps, respectively. Latency changes are relative to the
corresponding ten-step base policy.}
\label{tab:latency}
\small
\setlength{\tabcolsep}{2pt}
\begin{tabular*}{\linewidth}{@{}l@{\extracolsep{\fill}}ccccc@{}}
\toprule
& & & Success & Latency & \\
Backbone & Method & Steps & (\%) & (ms) & vs. Base \\
\midrule
FM-UNet & Base FM      & $a10$    & 56  & 77.5 & -- \\
        & EIP-Gaussian & $a4$     & 92  & 32.2 & $-58.4\%$ \\
        & EIP-Flow     & $p8{+}a4$ & 88 & 62.2 & $-19.6\%$ \\
\midrule
FM-DiT  & Base FM      & $a10$    & 42  & 47.0 & -- \\
        & EIP-Gaussian & $a4$     & 98  & 21.1 & $-55.1\%$ \\
        & EIP-Flow     & $p8{+}a4$ & 100 & 51.2 & $+8.9\%$ \\
\bottomrule
\end{tabular*}
\end{table}

\begin{table}[t]
\centering
\caption{Temporal thinning on StackCube with EIP-Flow: 5,000 training updates, $p8{+}a4$ inference, and two
evaluation seeds of 50 episodes each. Training time includes optimization and validation. Stride-8
subsamples the existing cache; inversion-time speedup is not measured.}
\label{tab:thinning}
\small
\setlength{\tabcolsep}{2pt}
\begin{tabular*}{\linewidth}{@{}c@{\extracolsep{\fill}}ccc@{}}
\toprule
Cache & Windows & Training time (s) & Success (\%) \\
\midrule
Full    & 15,264 & 195.0 & 78 \\
Stride-8 & 2,041 & 182.8 & 86 \\
\bottomrule
\end{tabular*}
\end{table}

\paragraph{Comparison with Retrieval and Initial-Pose Shifts.} On the configurations of Table~\ref{tab:retrieval}, we compare EIP with nearest-neighbor retrieval
from the same training bank and the MLP over three prior-training seeds (Table~\ref{tab:learned}).
EIP-Gaussian and EIP-Flow reach $93.3\!\pm\!0.8\%$ and $94.2\!\pm\!1.3\%$ macro-average success, versus
88.0\% for 1-NN retrieval, 61.0\% for the base policy, and $93.0 \pm 0.5\%$ for the MLP. We further
shift the initial end-effector pose with four increasing magnitudes (Table~\ref{tab:shifts}).
Without shift, averaging the 20 nearest retrieved starting points is competitive (95.5\%). As the
shift grows, retrieval approaches the base policy (46.0\% for 1-NN and 43.5\% for the 20-NN mean vs.
34.5\% at the largest shift), while the learned observation-conditioned predictors retain higher
success (53.0\% for the MLP and 55.0\% for EIP-Gaussian). Learning a conditional mapping, rather
than looking up the closest stored observation, thus matters when test observations move away from
the demonstration bank.

\paragraph{Offline Inversion Cost and Inference Latency.} We apply stride-8 temporal thinning before expert inversion, retaining the final eligible window of
each demonstration. On OpenMicrowave and FrontBowlOnPlate, the eligible training windows decrease
from 4,612 to 620 (86.6\%) and from 4,271 to 577 (86.5\%), respectively, reducing the number of
inversions needed to prepare prior training data. Complete action chunks and inverse-solver settings
are preserved. In a matched StackCube pilot with 5,000 prior-training updates and $p8{+}a4$ inference,
success increases from 78\% with the full cache to 86\% with stride-8 thinning
(Table~\ref{tab:thinning}). We report online cost separately: Table~\ref{tab:latency} compares the
success and latency of reduced-step EIP inference with the standard ten-step base policy.

\section{Conclusion}\label{sec:conclusion}

We study what expert action inversion reveals about the starting points of generative robot policies
and how this information can improve inference. Under invertible transport, inversion preserves
expert--policy distribution mismatch in starting-point space, while observation--starting-point
dependence explains why marginal matching alone can be insufficient. These insights motivate
observation-conditioned priors learned from expert-inverted actions with a frozen action generator.
Experiments show that EIP-Gaussian and EIP-Flow improve task success across simulation and
real-world tasks, while reduced-step inference lowers latency. Our findings establish expert
inversion as an interface for inference-time adaptation and motivate further study of expert
guidance.

\clearpage

\begingroup
\small
\section*{LLM Usage Statement}

The authors take full responsibility for all submitted content, regardless of any LLM or AI-tool
use. LLM-based tools were used only in an assistive capacity, to edit or refine author-produced
content in the following areas: writing and editing text; related work and citations; code and
implementation; experimental design, execution, and analysis of results; and figures, diagrams, and
visual material. No LLM or AI tool was used for data (synthetic data, dataset creation, or
annotation) or for research ideas, hypotheses, claims, or conclusions. The full manuscript, or major
parts of it, was not provided to an LLM provider to obtain reviewer-style feedback.

\bibliographystyle{ieeenat_fullname}
\bibliography{references}

\begin{thebibliography}{34}
\providecommand{\natexlab}[1]{#1}
\providecommand{\url}[1]{\texttt{#1}}
\expandafter\ifx\csname urlstyle\endcsname\relax
  \providecommand{\doi}[1]{doi: #1}\else
  \providecommand{\doi}{doi: \begingroup \urlstyle{rm}\Url}\fi

\bibitem[Abdal et~al.(2019)Abdal, Qin, and Wonka]{abdal2019image2stylegan}
Rameen Abdal, Yipeng Qin, and Peter Wonka.
\newblock {Image2StyleGAN: How to embed images into the StyleGAN latent space?}
\newblock In \emph{Proceedings of the IEEE/CVF International Conference on Computer Vision}, 2019.

\bibitem[Bai et~al.(2026)Bai, Jia, Hu, Li, Chen, An, Zuo, and Yang]{bai2026flash}
Jiaqi Bai, Jindou Jia, Yuxuan Hu, Gen Li, Xiangyu Chen, Tuo An, Kuangji Zuo, and Jianfei Yang.
\newblock {FLASH: Efficient visuomotor policy via sparse sampling}.
\newblock \emph{arXiv preprint arXiv:2605.15492}, 2026.

\bibitem[Black et~al.(2025)Black, Brown, Driess, Esmail, Equi, Finn, Fusai, Groom, Hausman, Ichter, Jakubczak, Jones, Ke, Levine, Li-Bell, Mothukuri, Nair, Pertsch, Shi, Smith, Tanner, Vuong, Walling, Wang, and Zhilinsky]{black2024pi0}
Kevin Black, Noah Brown, Danny Driess, Adnan Esmail, Michael~Robert Equi, Chelsea Finn, Niccolo Fusai, Lachy Groom, Karol Hausman, Brian Ichter, Szymon Jakubczak, Tim Jones, Liyiming Ke, Sergey Levine, Adrian Li-Bell, Mohith Mothukuri, Suraj Nair, Karl Pertsch, Lucy~Xiaoyang Shi, Laura Smith, James Tanner, Quan Vuong, Anna Walling, Haohuan Wang, and Ury Zhilinsky.
\newblock {$\pi_0$: A vision-language-action flow model for general robot control}.
\newblock In \emph{Proceedings of Robotics: Science and Systems}, 2025.

\bibitem[Cao et~al.(2026)Cao, Cao, Li, Xie, Du, Leng, Wu, and Jiang]{cao2026segdiff}
Haidong Cao, Wenjun Cao, Quanhao Li, Sicheng Xie, Zhiying Du, Jiaqi Leng, Zuxuan Wu, and Yu-Gang Jiang.
\newblock {SegDiff: Segmented trajectory diffusion for consistent and adaptive robot manipulation}.
\newblock \emph{arXiv preprint arXiv:2607.11027}, 2026.

\bibitem[Chen et~al.(2026)Chen, Ruan, and Kingston]{chen2026inspo}
Qingyi Chen, Joseph Ruan, and Zachary Kingston.
\newblock {Safe real-time policy steering via noise-space trajectory optimization for one-step generative policies}.
\newblock \emph{arXiv preprint arXiv:2609.21220}, 2026.

\bibitem[Chen et~al.(2018)Chen, Rubanova, Bettencourt, and Duvenaud]{chen2018neural}
Ricky T.~Q. Chen, Yulia Rubanova, Jesse Bettencourt, and David Duvenaud.
\newblock {Neural ordinary differential equations}.
\newblock In \emph{Advances in Neural Information Processing Systems}, 2018.

\bibitem[Chi et~al.(2023)Chi, Xu, Feng, Cousineau, Du, Burchfiel, Tedrake, and Song]{chi2023diffusion}
Cheng Chi, Zhenjia Xu, Siyuan Feng, Eric Cousineau, Yilun Du, Benjamin Burchfiel, Russ Tedrake, and Shuran Song.
\newblock {Diffusion policy: Visuomotor policy learning via action diffusion}.
\newblock \emph{arXiv preprint arXiv:2303.04137}, 2023.

\bibitem[Geng et~al.(2025)Geng, Wang, Wei, Li, Wang, An, Lou, Cheng, Li, Chen, Liang, Qian, Mao, Wan, Geng, Zhang, Lyu, Zhao, Zhang, Xu, Zhang, Zhao, Lu, Ding, Gong, Wang, Kuang, Wu, Jia, Dong, Huang, Wang, Malik, and Abbeel]{geng2025roboverse}
Haoran Geng, Feishi Wang, Songlin Wei, Yuyang Li, Bangjun Wang, Boshi An, Haozhe Lou, Charlie~Tianyue Cheng, Peihao Li, Haozhe Chen, Yutong Liang, Yuxi Qian, Jiageng Mao, Weikang Wan, Yiran Geng, Mingtong Zhang, Jiangran Lyu, Siheng Zhao, Jiazhao Zhang, Chaoyi Xu, Jialiang Zhang, Chengyang Zhao, Haoran Lu, Yufei Ding, Ran Gong, Yuran Wang, Yuxuan Kuang, Ruihai Wu, Baoxiong Jia, Hao Dong, Siyuan Huang, Yue Wang, Jitendra Malik, and Pieter Abbeel.
\newblock {RoboVerse: A unified platform, benchmark and dataset for scalable and generalizable robot learning}.
\newblock In \emph{Proceedings of Robotics: Science and Systems}, 2025.

\bibitem[Grathwohl et~al.(2019)Grathwohl, Chen, Bettencourt, Sutskever, and Duvenaud]{grathwohl2019ffjord}
Will Grathwohl, Ricky T.~Q. Chen, Jesse Bettencourt, Ilya Sutskever, and David Duvenaud.
\newblock {FFJORD: Free-form continuous dynamics for scalable reversible generative models}.
\newblock In \emph{International Conference on Learning Representations}, 2019.

\bibitem[Hairer et~al.(1993)Hairer, Nørsett, and Wanner]{hairer1993solving}
Ernst Hairer, Syvert~P. Nørsett, and Gerhard Wanner.
\newblock \emph{{Solving Ordinary Differential Equations I: Nonstiff Problems}}.
\newblock Springer, 2 edition, 1993.

\bibitem[Hertz et~al.(2023)Hertz, Mokady, Tenenbaum, Aberman, Pritch, and Cohen-Or]{hertz2023prompt}
Amir Hertz, Ron Mokady, Jay Tenenbaum, Kfir Aberman, Yael Pritch, and Daniel Cohen-Or.
\newblock {Prompt-to-prompt image editing with cross-attention control}.
\newblock In \emph{International Conference on Learning Representations}, 2023.

\bibitem[Ho et~al.(2026)Ho, Nguyen, Ha, Nguyen, Nguyen, Dinh, Vu, Nguyen, Le, and Vien]{ho2026paint}
Trong-Bao Ho, Quang-Tan Nguyen, Thien-Loc Ha, Gia-Binh Nguyen, Viet-Thanh Nguyen, Long Dinh, Minh~N. Vu, Duy M.~H. Nguyen, An~Thai Le, and Ngo~Anh Vien.
\newblock {Start right, arrive right: Asynchronous execution via initial noise selection}.
\newblock \emph{arXiv preprint arXiv:2606.19774}, 2026.

\bibitem[James et~al.(2020)James, Ma, Arrojo, and Davison]{james2020rlbench}
Stephen James, Zicong Ma, David~Rovick Arrojo, and Andrew~J. Davison.
\newblock {RLBench: The robot learning benchmark \& learning environment}.
\newblock \emph{IEEE Robotics and Automation Letters}, 2020.

\bibitem[Jia et~al.(2026{\natexlab{a}})Jia, An, Hu, Li, Li, Hou, Chen, Bai, Lyu, and Yang]{jia2026mars}
Jindou Jia, Tuo An, Yuxuan Hu, Gen Li, Jingliang Li, Bohan Hou, Xiangyu Chen, Jiaqi Bai, Bofan Lyu, and Jianfei Yang.
\newblock {MARS policy: Multimodality only when it matters}.
\newblock \emph{arXiv preprint arXiv:2605.29766}, 2026{\natexlab{a}}.

\bibitem[Jia et~al.(2026{\natexlab{b}})Jia, Li, Chen, An, Hu, Li, Guo, and Yang]{jia2026a2a}
Jindou Jia, Gen Li, Xiangyu Chen, Tuo An, Yuxuan Hu, Jingliang Li, Xinying Guo, and Jianfei Yang.
\newblock {Action-to-action flow matching}.
\newblock In \emph{Proceedings of Robotics: Science and Systems}, 2026{\natexlab{b}}.

\bibitem[Jiang et~al.(2025)Jiang, Fang, Roy, Lozano-Pérez, Kaelbling, and Ancha]{jiang2025streaming}
Sunshine Jiang, Xiaolin Fang, Nicholas Roy, Tomás Lozano-Pérez, Leslie~Pack Kaelbling, and Siddharth Ancha.
\newblock {Streaming flow policy: Simplifying diffusion/flow-matching policies by treating action trajectories as flow trajectories}.
\newblock \emph{arXiv preprint arXiv:2505.21851}, 2025.

\bibitem[Kang et~al.(2026)Kang, Kim, Wang, Zhao, and Lee]{kang2026warmprior}
Sinjae Kang, Chanyoung Kim, Kaixin Wang, Li Zhao, and Kimin Lee.
\newblock {WarmPrior: Straightening flow-matching policies with temporal priors}.
\newblock \emph{arXiv preprint arXiv:2605.13959}, 2026.

\bibitem[Lipman et~al.(2023)Lipman, Chen, Ben-Hamu, Nickel, and Le]{lipman2023flow}
Yaron Lipman, Ricky T.~Q. Chen, Heli Ben-Hamu, Maximilian Nickel, and Matt Le.
\newblock {Flow matching for generative modeling}.
\newblock In \emph{International Conference on Learning Representations}, 2023.

\bibitem[Liu et~al.(2023)Liu, Zhu, Gao, Feng, Liu, Zhu, and Stone]{liu2023libero}
Bo Liu, Yifeng Zhu, Chongkai Gao, Yihao Feng, Qiang Liu, Yuke Zhu, and Peter Stone.
\newblock {LIBERO: Benchmarking knowledge transfer for lifelong robot learning}.
\newblock In \emph{Advances in Neural Information Processing Systems}, 2023.

\bibitem[Lu et~al.(2026)Lu, Qin, Jiang, Wang, Zhang, Liang, Yang, Xu, and Zhao]{lu2026unisteer}
Junjie Lu, Xinyao Qin, Yuhua Jiang, Kaixin Wang, Chuheng Zhang, Bin Liang, Jun Yang, Min Xu, and Li Zhao.
\newblock {UniSteer: Unified noise steering for efficient human-guided VLA adaptation}.
\newblock \emph{arXiv preprint arXiv:2605.10821}, 2026.

\bibitem[Machado et~al.(2026)Machado, Chapin, Dellandrea, and Chen]{machado2026lafm}
Bruno Machado, Alexandre Chapin, Emmanuel Dellandrea, and Liming Chen.
\newblock {Flowing with purpose: Latent action guided flow matching policies for robotic manipulation}.
\newblock \emph{arXiv preprint arXiv:2606.23420}, 2026.

\bibitem[Mandlekar et~al.(2022)Mandlekar, Xu, Wong, Nasiriany, Wang, Kulkarni, Fei-Fei, Savarese, Zhu, and Martín-Martín]{mandlekar2021matters}
Ajay Mandlekar, Danfei Xu, Josiah Wong, Soroush Nasiriany, Chen Wang, Rohun Kulkarni, Li Fei-Fei, Silvio Savarese, Yuke Zhu, and Roberto Martín-Martín.
\newblock {What matters in learning from offline human demonstrations for robot manipulation}.
\newblock In \emph{Proceedings of the 5th Conference on Robot Learning}, pages 1678--1690. PMLR, 2022.

\bibitem[Mokady et~al.(2023)Mokady, Hertz, Aberman, Pritch, and Cohen-Or]{mokady2023null}
Ron Mokady, Amir Hertz, Kfir Aberman, Yael Pritch, and Daniel Cohen-Or.
\newblock {NULL-text inversion for editing real images using guided diffusion models}.
\newblock In \emph{Proceedings of the IEEE/CVF Conference on Computer Vision and Pattern Recognition}, pages 6038--6047, 2023.

\bibitem[Murray et~al.(2026)Murray, Chen, Bagaria, Fortier, Hellebrekers, Mullins, Gajarla, Mees, Cakmak, and Kolobov]{murray2026flowdagger}
Michael Murray, Daphne Chen, Simran Bagaria, Dean Fortier, Tess Hellebrekers, Galen Mullins, Harshavardhan Gajarla, Oier Mees, Maya Cakmak, and Andrey Kolobov.
\newblock {FlowDAgger: Human-in-the-loop adaptation of generative robot policies in latent space}.
\newblock \emph{arXiv preprint arXiv:2607.08877}, 2026.

\bibitem[{NVIDIA} et~al.(2025){NVIDIA}, Bjorck, Castañeda, Cherniadev, Da, Ding, Fan, Fang, Fox, Hu, Huang, Jang, Jiang, Kautz, Kundalia, Lao, Li, Lin, Lin, Liu, Llontop, Magne, Mandlekar, Narayan, Nasiriany, Reed, Tan, Wang, Wang, Wang, Wang, Xiang, Xie, Xu, Xu, Ye, Yu, Zhang, Zhang, Zhao, Zheng, and Zhu]{nvidia2025groot}
{NVIDIA}, Johan Bjorck, Fernando Castañeda, Nikita Cherniadev, Xingye Da, Runyu Ding, Linxi~``Jim'' Fan, Yu Fang, Dieter Fox, Fengyuan Hu, Spencer Huang, Joel Jang, Zhenyu Jiang, Jan Kautz, Kaushil Kundalia, Lawrence Lao, Zhiqi Li, Zongyu Lin, Kevin Lin, Guilin Liu, Edith Llontop, Loic Magne, Ajay Mandlekar, Avnish Narayan, Soroush Nasiriany, Scott Reed, You~Liang Tan, Guanzhi Wang, Zu Wang, Jing Wang, Qi Wang, Jiannan Xiang, Yuqi Xie, Yinzhen Xu, Zhenjia Xu, Seonghyeon Ye, Zhiding Yu, Ao Zhang, Hao Zhang, Yizhou Zhao, Ruijie Zheng, and Yuke Zhu.
\newblock {GR00T N1: An open foundation model for generalist humanoid robots}.
\newblock \emph{arXiv preprint arXiv:2503.14734}, 2025.

\bibitem[Peebles and Xie(2023)]{peebles2023scalable}
William Peebles and Saining Xie.
\newblock {Scalable diffusion models with transformers}.
\newblock In \emph{Proceedings of the IEEE/CVF International Conference on Computer Vision}, pages 4195--4205, 2023.

\bibitem[{Physical Intelligence} et~al.(2025){Physical Intelligence}, Black, Brown, Darpinian, Dhabalia, Driess, Esmail, Equi, Finn, Fusai, Galliker, Ghosh, Groom, Hausman, Ichter, Jakubczak, Jones, Ke, LeBlanc, Levine, Li-Bell, Mothukuri, Nair, Pertsch, Ren, Shi, Smith, Springenberg, Stachowicz, Tanner, Vuong, Walke, Walling, Wang, Yu, and Zhilinsky]{intelligence2025pi05}
{Physical Intelligence}, Kevin Black, Noah Brown, James Darpinian, Karan Dhabalia, Danny Driess, Adnan Esmail, Michael Equi, Chelsea Finn, Niccolo Fusai, Manuel~Y. Galliker, Dibya Ghosh, Lachy Groom, Karol Hausman, Brian Ichter, Szymon Jakubczak, Tim Jones, Liyiming Ke, Devin LeBlanc, Sergey Levine, Adrian Li-Bell, Mohith Mothukuri, Suraj Nair, Karl Pertsch, Allen~Z. Ren, Lucy~Xiaoyang Shi, Laura Smith, Jost~Tobias Springenberg, Kyle Stachowicz, James Tanner, Quan Vuong, Homer Walke, Anna Walling, Haohuan Wang, Lili Yu, and Ury Zhilinsky.
\newblock {$\pi_{0.5}$: A vision-language-action model with open-world generalization}.
\newblock \emph{arXiv preprint arXiv:2504.16054}, 2025.

\bibitem[Shukor et~al.(2025)Shukor, Aubakirova, Capuano, Kooijmans, Palma, Zouitine, Aractingi, Pascal, Russi, Marafioti, Alibert, Cord, Wolf, and Cadene]{shukor2025smolvla}
Mustafa Shukor, Dana Aubakirova, Francesco Capuano, Pepijn Kooijmans, Steven Palma, Adil Zouitine, Michel Aractingi, Caroline Pascal, Martino Russi, Andres Marafioti, Simon Alibert, Matthieu Cord, Thomas Wolf, and Remi Cadene.
\newblock {SmolVLA: A vision-language-action model for affordable and efficient robotics}.
\newblock \emph{arXiv preprint arXiv:2506.01844}, 2025.

\bibitem[Simsir and Oguz(2026)]{simsir2026lpds}
Hikmet Simsir and Ozgur~S. Oguz.
\newblock {Lagrangian perturbation diffusion steering: Latent reinforcement learning for generative policies}.
\newblock \emph{arXiv preprint arXiv:2606.01151}, 2026.

\bibitem[Song et~al.(2021)Song, Meng, and Ermon]{song2021denoising}
Jiaming Song, Chenlin Meng, and Stefano Ermon.
\newblock {Denoising diffusion implicit models}.
\newblock In \emph{International Conference on Learning Representations}, 2021.

\bibitem[Tang et~al.(2026)Tang, Chen, Wagenmaker, Finn, and Levine]{tang2026frs}
Andy Tang, William Chen, Andrew Wagenmaker, Chelsea Finn, and Sergey Levine.
\newblock {Improving robotic generalist policies via flow reversal steering}.
\newblock \emph{arXiv preprint arXiv:2606.13675}, 2026.

\bibitem[Wagenmaker et~al.(2025)Wagenmaker, Zhang, Nakamoto, Park, Yagoub, Nagabandi, Gupta, and Levine]{wagenmaker2025dsrl}
Andrew Wagenmaker, Yunchu Zhang, Mitsuhiko Nakamoto, Seohong Park, Waleed Yagoub, Anusha Nagabandi, Abhishek Gupta, and Sergey Levine.
\newblock {Steering your diffusion policy with latent space reinforcement learning}.
\newblock In \emph{Proceedings of the 9th Conference on Robot Learning}, pages 258--282. PMLR, 2025.

\bibitem[Wallace et~al.(2023)Wallace, Gokul, and Naik]{wallace2023edict}
Bram Wallace, Akash Gokul, and Nikhil Naik.
\newblock {EDICT: Exact diffusion inversion via coupled transformations}.
\newblock In \emph{Proceedings of the IEEE/CVF Conference on Computer Vision and Pattern Recognition}, pages 22532--22541, 2023.

\bibitem[Zhang et~al.(2026)Zhang, Sun, and Xiu]{zhang2026dlsrl}
Pengfei Zhang, Teng Sun, and Xianchao Xiu.
\newblock {Beyond noise steering: Dual-latent space reinforcement learning for generative robot policy}.
\newblock \emph{arXiv preprint arXiv:2609.11270}, 2026.

\end{thebibliography}
\endgroup

\end{document}